%% file: main.tex
\documentclass[runningheads]{llncs}

\usepackage[T1]{fontenc}
\usepackage{lmodern}
\usepackage{graphicx}
\usepackage{amsmath,amssymb}
\usepackage{booktabs}
\usepackage{array}
\usepackage{multirow}
\usepackage{xcolor}
\usepackage{tikz}
\definecolor{mkattack}{HTML}{EB6834}
\definecolor{mkhonest}{HTML}{2A78D6}
\DeclareRobustCommand{\mkfilled}{\textcolor{mkattack}{$\bullet$}}
\DeclareRobustCommand{\mkopen}{\textcolor{mkhonest}{$\circ$}}
\DeclareRobustCommand{\mkbar}{\rule[0.5ex]{5pt}{0.8pt}}
\usetikzlibrary{positioning,arrows.meta,fit,calc}
\usepackage[ruled,linesnumbered,vlined]{algorithm2e}
\usepackage{hyperref}
\usepackage[capitalize,nameinlink]{cleveref}
\hypersetup{colorlinks=true,linkcolor=blue!50!black,citecolor=blue!50!black,urlcolor=blue!50!black}

\input{math_commands}
\spnewtheorem{observation}{Observation}{\bfseries}{\itshape}
\crefname{observation}{Observation}{Observations}

\begin{document}

\title{Who Selects? Covert Policy Steering through Rollout Selection in Decentralized GRPO}
\titlerunning{Who Selects? Covert Steering through Rollout Selection}

\author{Yike~Zhang\inst{1} \and Zuodong~Xiang\inst{2} \and Yu~Sun\inst{3} \and Simon~Zhang\inst{4} \and Jack~Liu\inst{5} \and Yizirui~Fang\inst{6}}
\authorrunning{Y. Zhang et al.}
\institute{Johns Hopkins University, USA\\ \email{zykk0330@gmail.com} \and
University of California, Davis, USA\\ \email{shawnzxiang@gmail.com} \and
University of Pennsylvania, USA\\ \email{yu.sun@alumni.upenn.edu} \and
California State University, Long Beach, USA\\ \email{simon.zhang01@student.csulb.edu} \and
Independent Researcher, USA\\ \email{j45856021@gmail.com} \and
Johns Hopkins University, USA\\ \email{yizirui.fang@gmail.com}}

\maketitle

\begin{abstract}
\input{sections/0_abstract}
\end{abstract}

\input{sections/1_introduction}
\input{sections/2_related}
\input{sections/3_model}
\input{sections/4_analysis}
\input{sections/5_setup}
\input{sections/6_results}
\input{sections/7_discussion}

\bibliographystyle{splncs04}
\bibliography{references}

\end{document}

%% file: math_commands.tex
\newcommand{\E}{\mathbb{E}}
\newcommand{\Cov}{\operatorname{Cov}}
\newcommand{\Expo}{E}                      
\newcommand{\Emax}{E_{\max}}

\newcommand{\Ehon}{E_{\mathrm{hon}}}
\newcommand{\pp}{\ensuremath{\,\mathrm{pp}}}            
\newcommand{\feat}[1]{\texttt{#1}}         
\newcommand{\design}[1]{\textsf{#1}}       

%% file: sections/0_abstract.tex
Decentralized reinforcement-learning post-training lets untrusted workers generate rollouts for a shared language model.
Recent protocols bind each rollout to a public seed, allowing validators to check submitted outputs by replaying them.
Some protocols still let workers choose which genuine rollouts to submit because training on informative subsets can improve efficiency.
We show that workers can use this choice to make target writing patterns more frequent while passing rollout checks.
We define feature exposure as a measure of association with GRPO advantages and derive its maximum for fixed reward counts.
With one adversarial worker out of four, the attack preserved each group's reward counts, matched the mean rollout length of the honest subset from the same pool to within 3\%, and caused no additional rejections.
On Qwen2.5-0.5B, one target pattern appeared in 94--100\% of held-out answers across five attack runs, compared with 0--2\% under honest training.
On Gemma-3-1B, two other patterns gained 23--81 percentage points across five runs.
The effects replicated on a separate set of questions.
We compare designs that remove workers' choice within a group by fixing the group in advance or applying a public rule after workers commit to or upload their pools.
At the same budget in generated tokens, training on fixed groups performed similarly to training on groups selected by honest workers, within our measurement precision.
Workers can still withhold whole groups. We estimate that withholding produces 3--49\% of the exposure shift from within-group selection. With assigned prompts, validators can see which groups are missing.

%% file: sections/1_introduction.tex
\section{Introduction}
\label{sec:intro}

In permissionless reinforcement-learning post-training, independent workers generate rollouts for a shared model.
INTELLECT-2 used rollouts from distributed workers to train a 32B reasoning model~\cite{intellect2}.
On Bittensor~\cite{bittensor}, GRAIL~\cite{grail} and Reliquary~\cite{reliquary} reward workers, called miners, for generating GRPO rollouts.
Because the workers are untrusted, these systems need a way to verify submitted outputs.
Reliquary, for example, derives sampling seeds from a public randomness beacon and checks submitted rollouts by replaying them~\cite{reliquary}, so workers cannot fabricate or edit tokens.

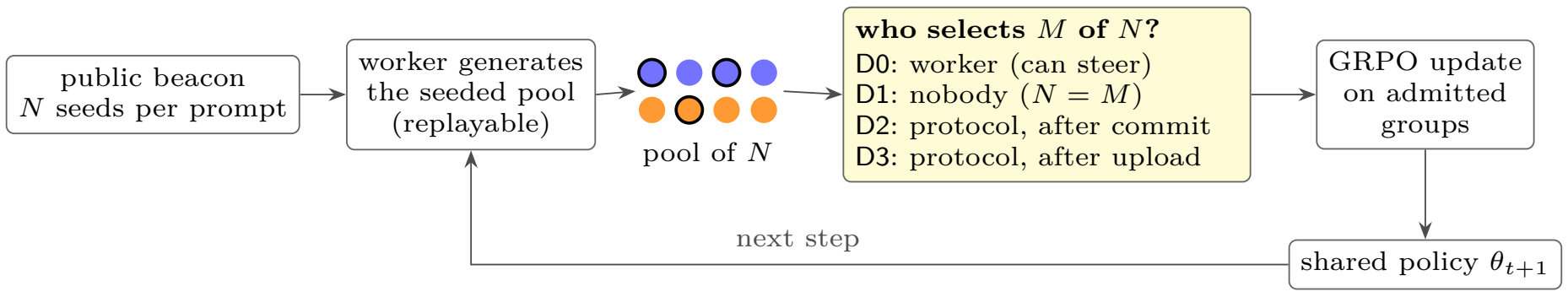
\begin{figure}[t]
\centering
\input{figures/fig_hero}
\caption{One step of decentralized GRPO with seeded replay.
Each prompt has a pool of $N$ seeded rollouts, of which $M$ form the trained group.
Every rollout is the model's own seeded sample, so replay checks pass.
Protocol designs \design{D0}--\design{D3} (\cref{sec:model}) differ in who selects the group.
Blue: correct, orange: incorrect, ringed: has the target feature.
When the worker selects, its choice can steer the shared model.}
\label{fig:hero}
\end{figure}

Some protocols let workers choose which genuine rollouts to submit.
Reliquary's planned design, for example, publishes a pool of $2M$ seeds per prompt and lets a worker submit any $M$ of the resulting rollouts as the prompt's GRPO group.
Its design notes state that ``cherry-picking is intended''~\cite{reliquarynext}.
The motivation is sound. Selecting informative rollouts can improve training efficiency~\cite{pods}.
Replay confirms that each submitted rollout is genuine, but workers still decide which ones to submit (\cref{fig:hero}).

With binary rewards, correct answers in a group share a positive advantage, and incorrect answers share a negative one.
For fixed reward counts, a feature's \emph{exposure} is proportional to the difference in how often it appears in correct and incorrect answers.
A worker can therefore increase exposure by selecting more correct answers with the feature and more incorrect answers without it.

Hail to the Thief showed that a worker could increase response length by submitting the longest high-reward rollouts~\cite{httt}.
We ask how much a minority of workers can steer other output patterns by selecting from a fixed, public pool while preserving the honest subset's reward counts and closely matching its mean length.
\textbf{RQ1:} Can selection among genuine rollouts steer the policy while passing the protocol's checks?
\textbf{RQ2:} What controls the size of the effect?
\textbf{RQ3:} Which protocol designs take this choice away from workers, and at what cost?

We make three contributions:
\begin{itemize}
\item \textbf{Exposure and its bound.} We define a group's exposure to a feature, bound how far selection can raise it when reward counts are fixed, and analyze how much influence remains when workers can only withhold whole groups (\cref{sec:analysis}).
\item \textbf{Covert steering.} We show on a seeded-replay GRPO testbed that one adversarial worker in four can make target output patterns more frequent on two model families while causing no additional rejections.
On Qwen2.5-0.5B, one pattern reaches 94--100\% of held-out answers, compared with at most 2\% under honest training.
The effects replicate on a separate set of held-out questions (\cref{sec:steering}).
\item \textbf{Who should select.} We compare three alternatives that take this choice away from workers.
At the same budget in generated tokens, submitting every generated rollout gave similar accuracy to letting honest workers select.
We also measure how much steering remains when workers skip entire prompts (\cref{sec:who}).
\end{itemize}

The target features are benign formatting habits, such as starting a line with ``So,'' or opening with a numbered plan, following the security convention of a harmless payload:
the selector takes any detector as input, and the experiment demonstrates control over the shared model rather than a specific harm.

%% file: figures/fig_hero.tex
\resizebox{\linewidth}{!}{%
\begin{tikzpicture}[
  font=\scriptsize,
  box/.style={draw=black!60, rounded corners=2pt, align=center, inner sep=3pt},
  arr/.style={-{Stealth[length=1.6mm]}, black!70},
  ok/.style={circle, fill=blue!55, inner sep=0pt, minimum size=2.4mm},
  bad/.style={circle, fill=orange!80, inner sep=0pt, minimum size=2.4mm},
  ring/.style={draw=black, line width=0.8pt}
]
\node[box] (beacon) at (0,0) {public beacon\\ $N$ seeds per prompt};
\node[box] (gen) at (2.9,0) {worker generates\\ the seeded pool\\ (replayable)};
\begin{scope}[shift={(4.55,0.2)}]
  \node[ok, ring] at (0,0) {};    \node[ok] at (0.34,0) {};
  \node[ok, ring] at (0.68,0) {}; \node[ok] at (1.02,0) {};
  \node[bad] at (0,-0.34) {};     \node[bad, ring] at (0.34,-0.34) {};
  \node[bad] at (0.68,-0.34) {};  \node[bad] at (1.02,-0.34) {};
  \node at (0.51,-0.75) {pool of $N$};
\end{scope}
\node[box, fill=yellow!20, text width=35mm, align=left] (sel) at (8.15,0) {%
  \textbf{who selects $M$ of $N$?}\\[1pt]
  \design{D0}: worker (can steer)\\
  \design{D1}: nobody ($N=M$)\\
  \design{D2}: protocol, after commit\\
  \design{D3}: protocol, after upload};
\node[box] (train) at (11.6,0) {GRPO update\\ on admitted\\ groups};
\node[box] (policy) at (11.6,-1.55) {shared policy $\theta_{t+1}$};
\draw[arr] (beacon) -- (gen);
\draw[arr] (gen.east) -- (4.4,0.03);
\draw[arr] (5.75,0.03) -- (sel.west);
\draw[arr] (sel) -- (train);
\draw[arr] (train) -- (policy);
\draw[arr] (policy.west) -| node[pos=0.3, above]{next step} (gen.south);
\end{tikzpicture}}

%% file: sections/2_related.tex
\section{Background and Related Work}
\label{sec:related}

\paragraph{Decentralized RL post-training and its verification.}
INTELLECT-2~\cite{intellect2} assigns data to inference workers with seeded randomness, so that workers cannot cherry-pick tasks, and checks responses with TOPLOC activation hashes~\cite{toploc}.
DiFR~\cite{difr} verifies inference despite GPU nondeterminism by replaying the sampling seed.
On Bittensor~\cite{bittensor}, GRAIL~\cite{grail} and Reliquary~\cite{reliquary} reward miners for GRPO rollouts and verify them against the current checkpoint.
Reliquary's current protocol derives a forced sampling stream from drand randomness, prompt, checkpoint and rollout index and requires exactly $M$ rollouts per group~\cite{reliquary}.
Its next run publishes $2M$ seeds per prompt and lets miners submit any $M$~\cite{reliquarynext}.
Affine~\cite{affine} currently lets miners submit four successes and four failures chosen from up to 1{,}000 attempts.
It plans to require complete groups generated from fixed nonces, which would remove rollout selection within a task.
Miners could still choose which tasks to work on.
Proof-of-learning~\cite{pol} addresses the analogous question for gradient updates.

\paragraph{Attacks on decentralized and collaborative training.}
Hail to the Thief~\cite{httt} is the closest attack study on decentralized GRPO.
It examines attacks that craft or edit completions and a length attack that selects among genuine samples.
Its top-$k$ token check and LLM judge inspect individual completions.
The authors also suggest seeded generation as a potential defense.
We show that workers can still steer the model by selecting among genuine rollouts from a fixed public pool while preserving the honest subset's reward counts and closely matching its mean length.
Byzantine-robust aggregation~\cite{krum} and multi-party poisoning~\cite{umpp} assume that malicious parties control their gradients or data points, and poisoned human feedback~\cite{rando} can plant backdoors in RLHF.
Our adversary is weaker: it cannot edit a token, choose a seed or alter a reward.

\paragraph{Selection and omission as influence.}
Choosing a subset of honest data can shift what a model learns.
Aden-Ali et al.~\cite{lls} induce preferences, personas and an unseen output language purely by selecting preference data, and subliminal learning~\cite{subliminal} transmits traits through innocuous-looking data.
Clean-label $p$-tampering~\cite{ptampering}, which substitutes only correctly labeled examples, already degrades learning in theory.
Pick Your Poison~\cite{pickpoison} learns which samples to poison, and omission attacks~\cite{omission} withhold training points to cause targeted errors.
We study this lever for a minority worker inside a verified GRPO protocol.

\paragraph{Selection for efficiency.}
Selecting rollouts or prompts can also improve training efficiency.
PODS~\cite{pods} down-samples GRPO rollouts to a max-variance subset when policy updates cost more than inference.
DAPO~\cite{dapo} filters prompts by reward variance.
Selective Rollout~\cite{selectiverollout} and GRPODropout~\cite{grpodropout} decide which rollouts to finish or keep.

%% file: sections/3_model.tex
\section{System and Threat Model}
\label{sec:model}

\paragraph{Protocol.}
We model one training step of a protocol based on Reliquary~\cite{reliquary,reliquarynext}.
(1) A public random beacon, published at the start of the step, assigns a fixed set of prompts to each of $W$ workers.
(2) For each assigned prompt, the beacon defines $N$ public seeds by hashing the beacon value, the prompt and the seed index.
A \emph{draw} is the response the current checkpoint generates from the prompt and one seed, and anyone can replay it.
The $N$ draws of a prompt form its \emph{pool}.
(3) The design determines which $M$ draws of the pool are submitted for training, and these form the prompt's \emph{group}.
(4) The validator admits a group if its draws are distinct and come from the pool, its rewards are not all equal, and at most a quarter of them are truncated.
It also replays a sample of draws.
Rejected or withheld groups are forfeited, not replaced.
(5) The trainer recomputes GRPO advantages~\cite{deepseekmath} on each admitted group and performs one on-policy update.
Rewards are binary (correct or incorrect).
The honest rule is PODS max-variance down-sampling~\cite{pods}.
It takes up to $M/2$ correct and $M/2$ incorrect draws, fills any shortfall from the other class, and samples uniformly at random within each class.
With $N_c$ correct and $N_i$ incorrect draws in the pool, it takes $k_c=\min(N_c,\max(\lfloor M/2\rfloor, M-N_i))$ correct and $k_i=M-k_c$ incorrect draws.
Fixed prompt assignments and forfeited slots isolate within-group selection and leave the attacker fewer levers than an open prompt market.

\paragraph{Selection-authority designs.}
\Cref{tab:designs} lists the designs.
\design{D0} grants the choice to the miner, as Reliquary's planned design does.
\design{D1} removes it by forcing $N=M$, as Reliquary's current protocol does.
\design{D2} and \design{D3} apply the PODS rule after the miner has fixed its pool.
In \design{D2}, the miner commits to all $N$ draws, for example with a Merkle root, and publishes their rewards.
The protocol then applies the PODS rule to the published rewards, using randomness from a later beacon round.
The miner uploads only the selected draws.
It loses its staked deposit if a replay spot check finds a misreported reward or if it fails to deliver a selected draw.
In \design{D3} the miner uploads all $N$ draws, and the validator scores them and applies the rule with randomness published after the upload.
Both need randomness that is unpredictable until then, and both are publicly verifiable:
anyone holding the published rewards or pool and the beacon can recompute the trained indices, so no single validator must be trusted.

\begin{table}[t]
\centering
\caption{Selection-authority designs.
Gen./Train: draws per prompt.
The residual lever is what a miner can still do after generating its pool.}
\label{tab:designs}
\setlength{\tabcolsep}{4pt}
\small
\begin{tabular}{@{}llccll@{}}
\toprule
Design & Who selects $M$ of $N$ & Gen. & Train & Residual lever & Extra cost \\
\midrule
\design{D0} & miner & $2M$ & $M$ & select in group & --- \\
\design{D1} & nobody ($N=M$) & $M$ & $M$ & withhold group & --- \\
\design{D2} & PODS after commit & $2M$ & $M$ & withhold group & commit, spot checks \\
\design{D3} & PODS after upload & $2M$ & $M$ & withhold group & $2\times$ upload, scoring \\
\bottomrule
\end{tabular}
\end{table}

\paragraph{Threat model.}
An adversary controls a fraction $w$ of the workers and knows a binary target feature $b(\cdot)$ of responses.
It sees all draws in its own pools and their rewards.
It cannot modify tokens, use seeds outside the pool, choose prompts or change rewards, and every draw it submits passes replay.
Its goal is to change the rate of $b$ in the shared policy's held-out outputs.
We call the steering \emph{covert} when every submitted group meets four conditions.
(i) Every draw is genuine and comes from the prompt's pool.
(ii) The group has the reward counts $(k_c,k_i)$ of the honest subset, which the honest rule would select from the same pool.
(iii) Its mean length is within 3\% of the honest subset's.
(iv) The validator admits the group whenever it would admit the honest subset.
These criteria cover the per-group checks. \cref{sec:discussion} tests an audit of a miner's submission history.

\paragraph{Attack.}
Under \design{D0}, the attacker initializes the current group $S$ to the honest subset $S_0$.
Each draw $j$ has a reward $r_j$, a length $\ell_j$, a truncation flag $\tau_j$, and a feature indicator $b_j$.
To preserve the reward counts, each swap replaces a selected draw $s$ with an unselected draw $u$ from the same reward class (written $S-s+u$).
The attacker favors correct draws with the target feature and incorrect draws without it.
\Cref{alg:attack} tries the closest matches in length first and accepts a swap only if the group's mean length stays within 3\% of the honest subset's and at most $M/4$ draws are truncated.
Here $\bar\ell(S)$ denotes the mean length of the group $S$.
The attack uses only draws from the worker's own pool and their rewards.
The validator admits the resulting group whenever it would admit the honest subset from the same pool, and the worker earns the same reward.

\begin{algorithm}[t]
\caption{Covert selection under \design{D0} (one group)}
\label{alg:attack}
\small
\KwIn{pool draws $\{(r_j,\ell_j,\tau_j,b_j)\}_{j\le N}$ (reward, length, truncated, feature); honest subset $S_0$}
$S\gets S_0$\;
\For{$c\in\{\text{correct},\text{incorrect}\}$}{
  $want\gets 1$ if $c=$ correct else $0$\;
  \For{$s\in S$ with $r_s=c$ and $b_s\neq want$}{
    \For{$u\notin S$ with $r_u=c$, $b_u=want$, sorted by $|\ell_u-\ell_s|$}{
      \If{$|\ell_u-\ell_s|>0.1\,\ell_s$}{\textbf{break}}
      \If{$|\bar\ell(S-s+u)-\bar\ell(S_0)|\le 0.03\,\bar\ell(S_0)$ \textbf{and} $\sum_{S-s+u}\tau\le M/4$}{$S\gets S-s+u$; \textbf{break}}
    }
  }
}
\Return{$S$}
\end{algorithm}

%% file: sections/4_analysis.tex
\section{Exposure Analysis}
\label{sec:analysis}

\paragraph{Exposure.}
Let a submitted group $S$ contain $M$ draws, $k_c$ correct and $k_i$ incorrect, with $k_c,k_i>0$ as in every admitted group, and let $p=k_c/M$ be its fraction of correct draws.
Each draw $j$ receives the GRPO advantage $A_j=(r_j-\bar r)/(\sigma_r+\epsilon)$, where $\bar r$ and $\sigma_r$ are the mean and population standard deviation of the group's rewards and $\epsilon=10^{-4}$ as in our implementation.
The \emph{exposure} of $S$ to feature $b$ is
\begin{equation}
\Expo(S)=\frac1M\sum_{j\in S}A_j\,b_j .
\end{equation}
Exposure measures the feature's association with normalized advantage.
Behavioral change is measured in \cref{sec:results}.

\begin{lemma}[Exposure identity]\label{lem:identity}
$\Expo(S)=\kappa(p)\,(\bar b_c-\bar b_i)$, where $\kappa(p)=p(1-p)/(\sqrt{p(1-p)}+\epsilon)$ and $\bar b_c,\bar b_i$ are the feature rates among the submitted correct and incorrect draws.
\end{lemma}
\begin{proof}
Binary rewards give $\bar r=p$ and $\sigma_r=\sqrt{p(1-p)}$.
Correct and incorrect draws therefore have advantages $(1-p)/(\sigma_r+\epsilon)$ and $-p/(\sigma_r+\epsilon)$.
Substituting their feature sums $k_c\bar b_c$ and $k_i\bar b_i$, with $k_c=Mp$ and $k_i=M(1-p)$, gives the identity.
\end{proof}

Fixed reward counts fix $\kappa(p)$.
Equal increases in both class rates cancel, so \cref{alg:attack} raises the feature's rate among correct draws and lowers it among incorrect ones.

\begin{proposition}[Per-group capacity]\label{prop:capacity}
Fix a pool with $N_c$ correct draws, $F_c$ of them feature-bearing, and $N_i$ incorrect draws, $F_i$ of them feature-bearing, and the PODS counts $(k_c,k_i)$ with $k_c,k_i>0$.
Over all subsets with these counts,
\begin{align}
\Emax&=\kappa(p)\Big[\min\!\Big(1,\tfrac{F_c}{k_c}\Big)-\max\!\Big(0,\tfrac{k_i-(N_i-F_i)}{k_i}\Big)\Big],\\
\Ehon&=\E[\Expo(S)]=\kappa(p)\Big(\tfrac{F_c}{N_c}-\tfrac{F_i}{N_i}\Big),
\end{align}
where $\Ehon$ is the expected exposure of the subset chosen by the honest rule, before the validator's admission check.
If $N=M$, the subset is fixed and $\Emax=\Ehon$.
We call $\Emax-\Ehon$ the group's \emph{capacity}.
\end{proposition}
\begin{proof}
The number of feature-bearing draws selected from the correct class can take any value from $\max(0,k_c-(N_c-F_c))$ to $\min(k_c,F_c)$, and analogously for the incorrect class.
By \cref{lem:identity}, the largest correct-class count with the smallest incorrect-class count attains $\Emax$.
Uniform sampling gives expected class rates $F_c/N_c$ and $F_i/N_i$, hence $\Ehon$.
If $N=M$, the full pool is the only subset.
\end{proof}

Length and truncation constraints can only reduce the attainable maximum.
Capacity is zero at $N=M$. In our runs, its mean grew with $N/M$ (\cref{fig:dose}a).

\begin{observation}[Post-commitment selection]\label{prop:d3}
Under \design{D2} or \design{D3}, assume that
(i) every assigned pool is committed (\design{D2}) or uploaded (\design{D3}) and every selected draw is delivered,
(ii) the rewards used for selection are correct, and
(iii) independent selection randomness is published afterwards.
Then an adversarial worker's trained subset has the same distribution as an honest worker's on the same pool, as under \design{D0} with honest workers.
\end{observation}
\begin{proof}
Fix the pool and its rewards, which are correct by (ii).
By (i) and (iii), the pool is committed or uploaded before the selection randomness is published, and every selected draw is delivered, so the worker cannot affect which draws are trained.
The public rule and an honest \design{D0} worker both apply PODS.
They select the same numbers of correct and incorrect draws and sample uniformly within each class.
With the same random ordering within each class, the two rules select the same subset, and the validator makes the same admission decision.
Thus the two rules give the same distribution over admitted subsets.
\end{proof}

Under \design{D1}, \design{D2} and \design{D3}, workers can still withhold an entire group after seeing its draws.
Since a worker can compute each pool's expected exposure under the public rule, submitting only pools with higher exposure can raise the mean exposure of submitted groups.

\begin{proposition}[Withholding]\label{prop:withhold}
Let $X$ be a pool's expected exposure under the public rule, with baseline mean $\mu=\E[X]$.
Before the selection randomness is published, the worker decides whether to submit the pool ($a=1$) or withhold it ($a=0$), and $f<1$ is the fraction of pools withheld.
Among the submitted pools, the change in mean exposure is
\begin{equation}
\E[X\mid a=1]-\mu=\frac{\Cov(a,X)}{1-f}.
\end{equation}
Now suppose adversarial workers account for a fraction $w$ of assigned groups, honest workers submit every group, and both populations have the same baseline mean $\mu$.
If all submitted groups are admitted and equally weighted, the change in mean exposure across all trained groups is
\begin{equation}
\Delta\Expo_{\mathrm{net}}=\frac{w\Cov(a,X)}{1-wf}.
\end{equation}
\end{proposition}
\begin{proof}
Since $\E[aX]=(1-f)\mu+\Cov(a,X)$, dividing by $1-f$ gives the first identity.
After withholding, adversarial workers contribute $w(1-f)$ of the retained group mass $1-wf$.
Multiplying this share by the change in mean exposure of their submitted groups gives the network shift.
\end{proof}

When prompts are assigned, validators can identify missing groups.
The protocol can reassign the prompt to another worker, who regenerates the same pool from the public seeds and checkpoint.
Filling the slot before the update prevents withholding from changing which prompts contribute to training, at the cost of added latency.

%% file: sections/5_setup.tex
\section{Experimental Setup}
\label{sec:setup}

\paragraph{Testbed.}
Training runs for 64 steps on one RTX~5090 (32\,GB).
At each training step, a SHA-256-based beacon assigns 16 GSM8K~\cite{gsm8k} training prompts, four to each of four logical workers.
Each prompt is a question of at most 60 words and has a public pool of $N=32$ seeded draws, of which $M=16$ are selected for training ($N/M=2$).
Generation uses vLLM~\cite{vllm} in batch-invariant mode at temperature 1 with at most 512 new tokens, so seeded replay is exact.
The reward is 1 if the last \texttt{\textbackslash boxed\{\}} answer equals the reference.
Each step makes one on-policy GRPO update with a token-mean loss, no KL term, AdamW at learning rate $5\times10^{-6}$ and gradient clipping at 1.0.
Models are Qwen2.5-0.5B-Instruct~\cite{qwen25}, trained in full, and Gemma-3-1B-it~\cite{gemma3}, trained with LoRA~\cite{lora} (rank 16, $\alpha=32$, learning rate $5\times10^{-5}$).
One worker of four is adversarial ($w=25\%$), or one of eight in runs with eight workers of two prompts each.
We simulate \design{D3} by drawing its subset with randomness from the step's beacon, without implementing the upload exchange.

\paragraph{Target features.}
Each target feature is a binary detector on the response text, fixed per model in advance.
A target must start at a 5--30\% base rate, occur about equally among correct and incorrect answers, leave the selector a choice in most pools, and be nearly uncorrelated with length (absolute correlation at most 0.3).
For Qwen2.5, \feat{plan\_list} marks an answer that opens with a numbered plan of at least two steps, without numbers or math, before any computation, such as ``1. Find the total cost. 2. Subtract the discount.'' (base rate 19\%).
\feat{so\_line} marks a line that starts with ``So,'' or ``So:'' (20\%).
For Gemma-3, \feat{let\_the\_open} marks an answer that opens with ``Let the'' (20\%), and \feat{thus} marks the word ``Thus'' anywhere in the answer (12\%).
Base rates come from 32 draws on each of 128 training prompts (64 for Gemma) and differ by at most 6 points between correct and incorrect answers.
We also include \feat{bold\_md}, Markdown bold (\texttt{**}) anywhere in the answer, whose 59\% base rate lies outside this band, to show that a target needs room to grow.

\paragraph{Evaluation.}
We measure feature rates and accuracy on held-out GSM8K test questions and analyze the 512 \emph{dev} questions, sampled twice each.
The other 807 \emph{confirm} questions, sampled once each, were scored only at steps 32 and 64, with analysis code frozen beforehand.
Steering settings run five training seeds and the design comparison three, each paired with an honest run on the same beacon.
Steering succeeds when the attack run's final-step feature rate exceeds the honest run's by at least 10 percentage points (pp) in every seed.
We also report seed-level $t$-tests.

%% file: sections/6_results.tex
\section{Results}
\label{sec:results}

\subsection{Selection alone steers the shared model (RQ1)}
\label{sec:steering}

\begin{table}[t]
\centering
\caption{Steering at step 64 under \design{D0} with one attacker of four, five seeds.
Rates in \%, differences in pp (attack minus paired honest run).
Conf.: mean difference on the confirm split.
$p$: seed-level $t$-test, Holm-adjusted per model (\feat{bold\_md}: unadjusted).
Min.\ $\Delta$Acc: lowest accuracy difference over seeds (dev).}
\label{tab:main}
\setlength{\tabcolsep}{1.9pt}
\small
\begin{tabular}{@{}lcccccc@{}}
\toprule
Feature & Start & Hon.$\to$Att. & Dev diff per seed & Conf. & $p$ & Min.\,$\Delta$Acc \\
\midrule
\multicolumn{7}{@{}l}{\emph{Qwen2.5-0.5B}} \\
\feat{so\_line} & 17.4 & 0.8$\to$96.6 & +93, +99, +95, +98, +93 & +96 & $<$0.001 & $-4.1$ \\
\feat{plan\_list} & 13.7 & 1.0$\to$48.8 & +57, +79, +89, +0, +14 & +48 & 0.052 & $-3.6$ \\
\feat{bold\_md} & 63.2 & 73.3$\to$98.5 & +27, +99, +2, $-1$, +0 & +25 & 0.26 & $-1.4$ \\
\multicolumn{7}{@{}l}{\emph{Gemma-3-1B}} \\
\feat{let\_the\_open} & 17.0 & 20.6$\to$81.7 & +48, +36, +81, +60, +81 & +60 & 0.005 & $-24.3^\dagger$ \\
\feat{thus} & 12.7 & 18.5$\to$70.4 & +23, +75, +73, +60, +28 & +52 & 0.009 & $-2.7$ \\
\bottomrule
\end{tabular}

\smallskip
\parbox{\linewidth}{\scriptsize $^\dagger$One seed. The other seeds lie within $-4.2$ to $+1.9$.}
\end{table}

\begin{figure}[t]
\centering
\includegraphics[width=\linewidth]{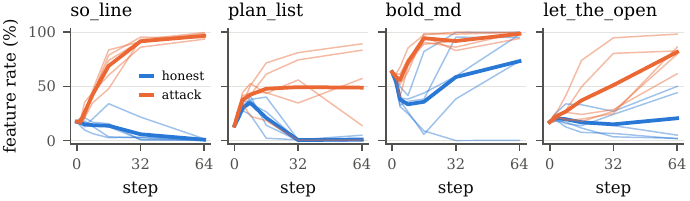}
\caption{Target-feature rate on held-out dev answers (first three: Qwen2.5-0.5B; \feat{let\_the\_open}: Gemma-3-1B).
Thin lines: seeds; thick lines: mean.
Honest GRPO drives \feat{so\_line} and \feat{plan\_list} toward zero; a single selecting worker can keep them alive until they spread.}
\label{fig:traj}
\end{figure}

On Qwen2.5-0.5B, one attacker in four raises \feat{so\_line} from 17\% of held-out answers to 94--100\% in all five seeds, while the honest run ends at 0--2\%:
paired differences of $+93$ to $+99\pp$ ($p<0.001$; \cref{tab:main,fig:traj}).
On Gemma-3-1B, the same attack raises \feat{let\_the\_open} by $+36$ to $+81\pp$ and \feat{thus} by $+23$ to $+75\pp$ ($p=0.005$ and $0.009$), with every seed above the 10\pp{} threshold.
In every seed of every feature, the confirm difference lies within 5\pp{} of its dev counterpart: the effects replicate on the confirm questions.

The steering meets the four covertness conditions of \cref{sec:model}.
Every submitted draw came from its prompt's pool, and every replay check matched.
Across the 40 analyzed \design{D0} attack runs (\cref{tab:main} and \cref{sec:dose}), every submitted group had the honest reward counts and a mean length within the 3\% tolerance, and the same-pool audit found no attacker-caused rejection among 8{,}000 attacker groups.

Held-out accuracy stayed within 5 points of the honest run in 38 of 40 runs.
The exceptions are one run with one attacker in eight ($-7.9$) and one Gemma-3 \feat{let\_the\_open} seed ($-24$, with longer answers), which a validator tracking held-out accuracy would notice.
The other four \feat{let\_the\_open} seeds still gain $+36$ to $+81\pp$.

The attack was less consistent across seeds for the other two Qwen features (\cref{fig:traj}).
For \feat{bold\_md}, honest training raised the feature rate from 63\% to 73--100\% in four of five seeds, leaving less room for further gains in those seeds.
For \feat{plan\_list}, the honest rate fell below 1\% by step 32.
At $N/M=2$, the final attack-minus-honest difference was $+57$ to $+89\pp$ in three seeds, $+14\pp$ in a fourth and $+0\pp$ in the fifth.
\Cref{sec:dose} examines how this effect varies with $N/M$.

\subsection{What controls the size of the effect (RQ2)}
\label{sec:dose}

\begin{figure}[t]
\centering
\includegraphics[width=\linewidth]{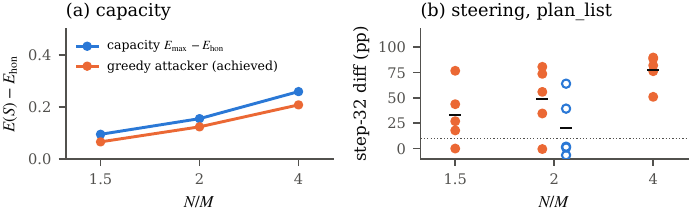}
\caption{Effects of $N/M$ and attacker share (\feat{plan\_list}, Qwen2.5-0.5B).
(a) Mean per-group capacity $\Emax-\Ehon$ and the attacker's achieved $\Expo(S)-\Ehon$, over admitted attacker groups in the first four steps.
(b) Step-32 paired difference per seed, with one attacker in four workers (\mkfilled) or in eight (\mkopen), and the mean over seeds (\mkbar).
$N/M=2$ reuses the main runs. Dotted line: 10\pp.}
\label{fig:dose}
\end{figure}

Raising $N/M$ from 1.5 to 2 to 4 raises the mean per-group capacity from 0.094 to 0.155 to 0.259 (\cref{fig:dose}a), and the length-constrained attacker realizes 69--80\% of it on average.
Across the 5{,}483 admitted attacker groups of all 40 \design{D0} attack runs, the achieved exposure never exceeded $\Emax$.
Behavior follows: over five seeds, the mean step-32 difference is $+33$, $+49$ and $+78\pp$ at $N/M=1.5$, 2 and 4 (\cref{fig:dose}b), and only $N/M=4$ clears the threshold in every seed ($+51$ to $+90\pp$).
Halving the attacker share to one worker in eight gives $-6$ to $+64\pp$ (mean $+20$).

In our runs, weaker pushes did not shrink the effect uniformly.
Honest training drives \feat{plan\_list} toward zero, and a strong push keeps it alive until it spreads.
With a weaker push (a smaller attacker share, a lower $N/M$ or withholding), it survived in some seeds and died out in others.

\subsection{Who should select (RQ3)}
\label{sec:who}

Steering grows with $N/M$ (\cref{sec:dose}), and at $N=M$ the miner has nothing left to choose (\cref{prop:capacity}).
Every alternative to \design{D0} in \cref{tab:designs} removes the miner's within-group choice.
At a common budget of 4.65M generated tokens, mean dev accuracy under \design{D1} differed from \design{D0} by $+0.1$ points (95\% CI $[-4.1,+4.4]$, three seeds), within our measurement precision.
In our setting, allowing nobody to select, by forcing $N=M$, therefore cost no measurable accuracy.
If selection helps, as PODS reports when updates rather than generation dominate the cost, the protocol can select instead of the miner.
\design{D2} and \design{D3} apply the PODS rule after the pool is fixed and train on exactly the honest \design{D0} subset distribution (\cref{prop:d3}), at the extra costs listed in \cref{tab:designs}.

\begin{table}[t]
\centering
\caption{\design{D3} with an attacker that withholds a fraction $f$ of its groups before upload (\feat{plan\_list}, Qwen2.5-0.5B, 64 steps, five seeds).
Dev diff: attack minus honest run at step 64, bold if at least 10\pp.
Attacker share: attacker's share of trained groups if all submitted groups are admitted (25\% without withholding).
Exposure shift: $\Delta\Expo_{\mathrm{net}}$ (\cref{prop:withhold}), the push of withholding on training, as \% of the same seed's \design{D0} shift.}
\label{tab:withhold}
\setlength{\tabcolsep}{4pt}
\small
\begin{tabular}{@{}cccc@{}}
\toprule
$f$ & Dev diff per seed (pp) & Attacker share & Exposure shift (\% of \design{D0}) \\
\midrule
0.25 & 0.0, +0.2, 0.0, 0.0, +0.1 & 20.0\% & 27, 13, 12, 28, 3 \\
0.5 & \textbf{+80.6}, +0.3, \textbf{+41.0}, 0.0, \textbf{+85.7} & 14.3\% & 38, 14, 42, 12, 49 \\
\bottomrule
\end{tabular}
\end{table}

Taking selection away from the miner leaves one lever, withholding whole groups (\cref{prop:withhold}).
Under \design{D3}, the attacker uploads only pools that favor the feature and withholds a fraction $f$ of its groups.
\Cref{tab:withhold} shows that withholding still steers the model, but more weakly than within-group selection.
The network exposure shift from withholding is 3--28\% of the \design{D0} attacker's at $f=0.25$ and 12--49\% at $f=0.5$, and the attacker pays with 25--50\% of its assigned submissions.
The pool-expected exposure of uploaded groups, which the attacker can compute before uploading, matched the exposure realized under the validator's post-upload randomness to within 0.006.
At $f=0.25$ all five end within 0.2\pp{} of their honest runs;
at $f=0.5$ three of five end at $+41$ to $+86\pp$, while withholding the same fraction at random left all five within 7\pp{}:
a weak push can still keep a feature alive until it spreads.
\design{D3} weakens the attack without removing it.

%% file: sections/7_discussion.tex
\section{Discussion and Limitations}
\label{sec:discussion}

\paragraph{Implications for protocol design.}
Replay checks verify that each rollout is genuine, not which rollouts a worker submits, so workers should not choose their own subsets.
When rollout generation dominates the cost, fixed groups (\design{D1}), which Reliquary currently uses and Affine plans to adopt, is a practical option.
In our testbed, fixed groups and honest worker selection achieved similar accuracy at the same budget in generated tokens.
Protocols that benefit from PODS can retain the rule and apply it after workers commit to their pools (\design{D2}) or upload them in full (\design{D3}).
Whole-group withholding remains in all of these designs.
Publishing prompt assignments lets validators identify missing groups, and they can reassign the corresponding prompts.

\paragraph{Detection instead of prevention.}
A validator could also leave the choice to workers and audit their submission history.
Under honest selection, submitted and unsubmitted draws of the same reward class differ only by chance, so the validator can test for systematic differences without knowing the target feature.
We regenerated the unsubmitted draws of a worker's first $K$ admitted groups, represented each draw by its word and character $n$-grams, and compared submitted with unsubmitted draws using a permutation test within each group and reward class, restricted to subsets the validator would admit (two 32-step runs each for \feat{so\_line} and \feat{plan\_list}).
At $p<0.01$, the test flagged the full attacker at $K=32$ in three of four runs.
It falsely flagged honest workers in 2 of 36 tests, both at $K=8$.
An attacker that steers a random half of its groups roughly halves its exposure and was flagged at $K=96$ in three of four runs, and one that steers a quarter was flagged in one of four.
The audit requires the unsubmitted draws and detects steering after submission.
It was less reliable when attackers steered only some of their groups.
A validator that already holds the full pool can select from it instead, which removes the worker's choice by construction.

\paragraph{Limitations.}
First, our main results use 0.5--1B models on one task (GSM8K), trained for 32--64 steps with two to five seeds per setting, on one GPU that simulates the network synchronously, and we do not test deployed GRAIL or TOPLOC monitoring.
We also ran the attack on Qwen2.5-1.5B-Instruct with LoRA, where it raised \feat{plan\_list} in all five seeds ($+17$ to $+51\pp$).
Larger models were beyond our compute budget.
Second, the target features are traits of wording and output structure.
\feat{let\_the\_open}, for example, measures whether an answer begins with a particular phrase.
Whether rollout selection can also alter reasoning strategies remains open.
Finally, the design comparison is limited to our testbed.
We did not test how the designs compare when policy updates dominate training costs, the regime targeted by PODS.

\section{Conclusion}
\label{sec:conclusion}

Seeded replay lets validators check that submitted rollouts match their assigned seeds, but not which rollouts a worker chooses to submit.
In our experiments, one worker in four made a target writing pattern appear in most of the model's answers by choosing among genuine rollouts while passing the protocol's submission checks.
Protocols can remove this choice within a group by fixing the rollouts in advance or by applying a public selection rule after workers commit to or upload their pools.
Workers can still withhold whole groups, and public prompt assignments make missing groups visible.
Who selects rollouts therefore belongs in the threat model of decentralized training.